\documentclass[letterpaper, 10 pt, conference]{ieeeconf}
\IEEEoverridecommandlockouts
\usepackage{mathptmx}
\usepackage{amsmath,amssymb}
\usepackage{mathtools}
\usepackage{bbm}

\usepackage{graphicx}
\usepackage[table]{xcolor}
\usepackage{booktabs}

\usepackage{float}
\floatstyle{ruled}
\newfloat{algorithm}{tbp}{loa}
\floatname{algorithm}{Algorithm}
\usepackage{algpseudocode}
\usepackage{zref-savepos}

\let\labelindent\relax
\usepackage{enumitem}
 \usepackage{dsfont}

\usepackage{amsmath}
\usepackage{bbm}
\usepackage{algorithm}
\usepackage{algpseudocode}
\usepackage{xcolor}
\usepackage{zref-savepos}

\definecolor{cS}{RGB}{46,95,168}
\definecolor{cU}{RGB}{46,139,87}
\definecolor{cA}{RGB}{176,58,46}

\algrenewcommand\algorithmicrequire{\textbf{Given:}}
\algrenewcommand\alglinenumber[1]{%
  \scriptsize\textcolor{black}{#1:}}

\newdimen\tomppiheight
\newcommand{\tomppiphase}[2]{%
  \Statex\hspace{\algorithmicindent}%
  \rule{0pt}{1.30\baselineskip}%
  \zsaveposy{tomppi-#1-top}%
  \begingroup
  \tomppiheight=\dimexpr
    \zposy{tomppi-#1-top}sp
    -\zposy{tomppi-#1-bottom}sp\relax
  \ifdim\tomppiheight>0pt
    \smash{\rlap{%
      \hspace{-.3em}%
      \color{#1!8}%
      \rule[\dimexpr-\tomppiheight
        -.39\baselineskip\relax]
        {\dimexpr\linewidth
        -\algorithmicindent+.1em\relax}
        {\dimexpr\tomppiheight
        +1.2\baselineskip\relax}%
    }}%
  \fi
  \endgroup
  \color{#1}\textbf{#2}%
}

\usepackage{cite}
\usepackage[hidelinks]{hyperref}

\newcounter{problem}
\newenvironment{problem}[1][]{%
  \par\smallskip\refstepcounter{problem}%
  \noindent\textbf{Problem~\theproblem}%
  \if\relax\detokenize{#1}\relax\else\ (#1)\fi\textbf{.}}%
  {\par}

\title{\LARGE \bf
Timestep Sampling: A Framework for Adding Explicit Time
Optimisation to MPPI in Robot Motion Planning}

\author{Zhenyu Gao, Yuanchang Liu, Cunjia Liu, and Yunda Yan %
\thanks{Corresponding author: Yunda Yan.}
    \thanks{Zhenyu Gao and Yunda Yan are with the Department of Computer Science, University College London, WC1E 6BT, London, U.K. (e-mail: zhenyu.gao.24@ucl.ac.uk, yunda.yan@ucl.ac.uk).}
       \thanks{Yuanchang Liu is with the
Department of Mechanical Engineering, University College London, WC1E 6BT, London, U.K. (e-mail: yuanchang.liu@ucl.ac.uk).}
  \thanks{Cunjia Liu is with the Department of Aeronautical and Automotive Engineering, Loughborough University, LE11 3TU, Loughborough,
U.K. (e-mail: c.liu5@lboro.ac.uk).}
}

\begin{document}

\maketitle
\thispagestyle{empty}
\pagestyle{empty}

\begin{abstract}
Robots often need to complete tasks as quickly as possible
while respecting physical constraints.
Several variants of model predictive path integral (MPPI)
control encourage faster task completion indirectly by
rewarding progress over a fixed time horizon. To optimise the time horizon explicitly, we propose
Time-Optimal MPPI (TO-MPPI), a flexible extension to
existing MPPI methods that introduces only one additional
continuous decision variable.
By jointly sampling the control sequence and the prediction
timestep, TO-MPPI allows rollouts within the same update to
span different time horizons while keeping the number of
prediction steps fixed.
A variational inference formulation yields shared importance
weights for updating both variables. When the optimised timestep is shorter than the system's
control period, an execution alignment step adapts the
resulting plan for execution.
Across three case studies involving autonomous racing, rocket landing
and mobile robot navigation, timestep sampling reduces mean
task completion time by 19--52\% for standard MPPI and
19--44\% for MPPI with progress costs, with modest
computational overhead.
\end{abstract}

\section{Introduction}
\label{sec:intro}
\subsection{Motivation}

\begin{figure}[!ht]
    \centering
    \includegraphics[width=\columnwidth]
    {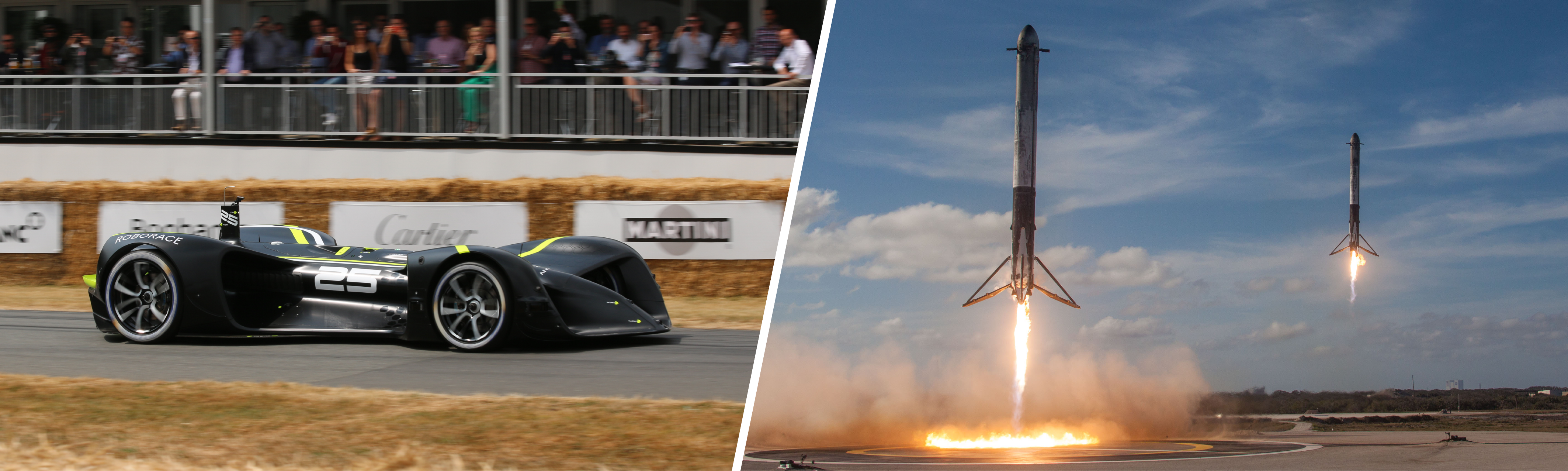}
    \caption{Time-critical motion planning in autonomous
racing (left) and rocket landing (right).
    Photographs by
    \href{https://www.flickr.com/photos/95472204@N03/43417137212/}
    {f1superracer}
    (\href{https://creativecommons.org/licenses/by/2.0/}
    {CC BY 2.0}) and
    \href{https://www.flickr.com/photos/spacex/25254688767/}
    {SpaceX} (CC0), respectively. Both images are cropped.}
    \label{fig:time_critical}
\end{figure}

Time-critical motion planning under physical constraints
is a long-standing challenge in robotics.
Time optimisation can serve both competitive and economic
objectives, as illustrated in Fig.~\ref{fig:time_critical}.
In autonomous racing, the aim is to minimise lap time,
while in rocket landing, optimising descent time and
thrust can reduce propellant consumption.
These tasks motivate the following optimal control
formulation, in which the time horizon is a decision
variable.

\begin{problem}[Continuous-time problem]\label{pb:continuous}
\begin{equation}
\begin{aligned}
\min_{u(\cdot),\,T}\quad
  & \phi(x(T)) + c_T T+ \int_{0}^{T} \ell(x(t),u(t))\,\mathrm{d}t \\
\text{s.t.}\quad
  & x(0)=x_{\mathrm{init}},\\
  & \dot{x}(t) = f(x(t),u(t)),\quad t\in[0,T],\\
  & x(t)\in\mathcal{X},\ \ u(t)\in\mathcal{U},\quad t\in[0,T],\\
  & x(T)\in\mathcal{X}_f
\end{aligned}
\label{eq:continuous_ocp}
\end{equation}
\end{problem}
\noindent
where $x_{\mathrm{init}}$ is the given initial state,
$x(t)\in\mathbb{R}^n$ and $u(t)\in\mathbb{R}^m$ are the state and
control input, and $f$ describes the system dynamics. The sets
$\mathcal{X}$ and $\mathcal{U}$ specify admissible states and inputs.
The terminal set $\mathcal{X}_f\subseteq\mathcal{X}$ represents the
target of the task, which the trajectory must reach at $t=T$. Both $u(\cdot)$ and the time horizon $T>0$ are decision variables.
The explicit time penalty $c_T T$, with $c_T> 0$, encourages
earlier arrival at the target, while the stage cost $\ell$
and terminal cost $\phi$ account for other performance objectives.

 To obtain a finite-dimensional problem, we discretise the time horizon
$T$ into $N\in \mathbb{N}_+$ uniform steps of duration $\Delta t$, so that
$T=N\Delta t$ can be varied through either the number of steps $N$ or
the continuous timestep $\Delta t$.
 Let $x_k$ denote the state at time $k\Delta t$ and
$U=(u_0,\ldots,u_{N-1})\in\mathbb{R}^{mN}$ the control sequence. The map $f_d$ propagates $x_k$ over $\Delta t$ with $u_k$ held constant, e.g., using forward Euler or fourth-order Runge--Kutta. The stage cost integral is approximated by a left Riemann sum.  The state, input and terminal constraints are relaxed by adding violation penalties to the objective, so trajectories that violate these constraints can still be evaluated. This yields the following discrete-time problem.


\begin{problem}[Discrete-time problem]\label{pb:discrete}
\begin{equation}
\begin{aligned}
\min_{U,\,N,\,\Delta t}\
  & \underbrace{\phi(x_N) + c_{\mathrm f}\mathds{1}_{\{x_N\notin\mathcal{X}_f\}}}_{\phi_d(x_N)}+ \underbrace{
    c_T N\Delta t+c_{\Delta t}\mathds{1}_{\{\Delta t\notin\mathcal{T}\}}}_{\mathclap{\substack{\text{constant in}\\ \text{standard MPPI}}}} \\
  & \hspace{0.3em}+ \sum_{k=0}^{N-1}
   \underbrace{
      \ell(x_k,u_k)\Delta t
      + c_{\mathrm u}\mathds{1}_{\{u_k\notin\mathcal{U}\}} + c_{\mathrm x}\mathds{1}_{\{x_k\notin\mathcal{X}\}}
     }_{\ell_d(x_k,u_k,\Delta t)}
    \\
\text{s.t.}\quad
  & x_0=x(0), \\
  & x_{k+1}=f_d(x_k,u_k,\Delta t),
    \quad k=0,\ldots,N-1
\end{aligned}
\label{eq:discrete_ocp}
\end{equation}
\end{problem}
\noindent
where $\phi_d$ denotes the terminal cost augmented with
the terminal constraint penalty, and $\ell_d$ combines the
discretised running cost with the state and input constraint
penalties. The set $\mathcal T$ specifies the admissible
timesteps.  Since each rollout uses a single timestep, the
timestep penalty is applied only once per rollout. The weights $c_{\mathrm x},c_{\mathrm u},c_{\Delta t},
c_{\mathrm f}> 0$ correspond to state, input, timestep
and terminal constraint violations, respectively. The indicator $\mathds{1}_{\{\cdot\}}$ equals $1$ if its
condition holds and $0$ otherwise.\footnote{Other penalty
functions can also be used to quantify constraint violations.}
Finite penalty weights do not, in general, guarantee
satisfaction of the original hard constraints.

In practice, the running cost $\ell$ or the terminal cost
$\phi$ may be non-differentiable or even discontinuous. Sampling-based optimisation can handle such costs by evaluating candidate trajectories directly, without
requiring cost derivatives.  For closed-loop control, this work adopts model predictive
path integral (MPPI) control~\cite{williams2018information,honda2026probabilistic}.
At each control step, MPPI rolls out sampled control
sequences from the current state and updates the nominal
sequence using a cost-weighted average of the samples.  In standard MPPI, both $N$ and $\Delta t$ are prescribed.
Consequently, the time penalty and the timestep constraint
penalty are constant across all rollouts and leave the
normalised weights unchanged. Explicitly optimising the time horizon $T=N\Delta t$
therefore requires varying at least one of these quantities.
However, jointly sampling $N$ and $U$ poses two difficulties
for the standard MPPI update.
First, a weighted average of integer step counts need not
be an integer. Second, varying $N$ changes the dimension
of the control sequence $U\in\mathbb{R}^{mN}$, preventing
direct averaging across samples.

\begin{figure}[t]
  \centering
  \includegraphics[width=1\columnwidth]{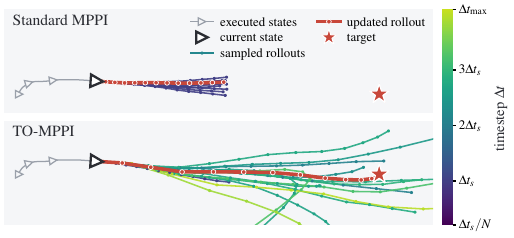}
\caption{Standard MPPI (top) and TO-MPPI (bottom).
All rollouts start from the same state and use $N$
prediction steps. Colours indicate the timestep $\Delta t$.
Standard MPPI fixes $\Delta t=\Delta t_s$, whereas TO-MPPI
samples one timestep per rollout from
$\mathcal T=[\Delta t_s/N,\Delta t_{\max}]$, allowing
$T=N\Delta t$ to vary while ensuring $T\geq\Delta t_s$.
Red curves show the updated trajectories. In this example,
only TO-MPPI reaches the target.}
  \label{fig:mechanism}
\end{figure}

The key idea of the proposed \emph{Time-Optimal MPPI}
(TO-MPPI) framework is to keep $N$ fixed and
\textit{augment the MPPI sampling space with a single
continuous decision variable, the prediction timestep
$\Delta t$.}
For each rollout $i$, this extension can be expressed as
\[
\underbrace{U^{(i)}\in\mathbb{R}^{mN}}_{\text{Standard MPPI}}
\quad\longrightarrow\quad
\underbrace{(U^{(i)},\Delta t^{(i)})\in\mathbb{R}^{mN+1}}
_{\text{TO-MPPI}}.
\]
Each rollout uses its sampled timestep $\Delta t^{(i)}$
throughout all $N$ prediction steps, giving a time horizon
$T^{(i)}=N\Delta t^{(i)}$.
Since the time horizon can now vary across rollouts,
the explicit time penalty $c_TT^{(i)}$ influences their
relative weights. The shared weights enable joint optimisation of control
and timing, as illustrated in Fig.~\ref{fig:mechanism}.

\subsection{Related Work}

Deterministic methods have long treated the time horizon as an explicit decision variable. Non-differentiable or discontinuous costs can make standard derivative-based solvers difficult to apply. Among sampling-based methods, several
closed-loop MPPI variants encourage faster task completion
indirectly through progress costs.

\emph{Deterministic optimisation methods.}
With a fixed timestep $\Delta t$, jointly optimising the control
sequence $U$ and the prediction steps $N$ yields a mixed-integer
problem.  A direct approach solves the optimal control problem
for each candidate $N$ and selects the lowest-cost solution.
The computational cost of enumerating candidate horizons can
be reduced by reusing value functions across
them~\cite{stachowicz2022optimal,dai2025hop}.
The time horizon $T=N\Delta t$ is restricted to integer multiples
of $\Delta t$, so finer temporal resolution over the same time
range increases the number of candidate horizons and thus the
computational load.

An alternative holds $N$ fixed within each solve and jointly optimises $U$ and the continuous timestep $\Delta t$. 
The resulting problem can be tackled with general-purpose
nonlinear programming solvers~\cite{rosmann2021stabilizing},
with methods based on the iterative linear quadratic
regulator~\cite{howell2019altro}, or by successive
convexification~\cite{szmuk2018successive}. This problem can also be formulated within a Bayesian
inference framework and solved using an approximate
expectation--maximisation algorithm~\cite{rawlik2010approximate}.

In their formulations, the standard derivative-based solvers typically require smoothing or reformulation to handle non-differentiable or discontinuous costs. This additional modelling effort can complicate their use in complex robotic applications.

\emph{Sampling-based optimisation methods.}
Free-terminal-time optimisation has been studied in open-loop
motion planning using the cross-entropy
method~\cite{kobilarov2012cross}.
Given the sensitivity of open-loop execution to disturbances
and model mismatch, this work focuses on explicit time
optimisation in closed-loop MPPI. Several existing MPPI variants use progress costs to encourage faster task completion indirectly.  In drone racing, for example, a progress objective rewards reductions in the distance to the current target gate~\cite{zhao2025rethinking}.
In quadrotor navigation, a progress term rewards displacement between successive predicted positions when the goal is in direct line of sight~\cite{zhai2025pa}.

Other MPPI methods prescribe or adapt the timestep schedules to suit
the specific task and robot. For reactive manipulation, smaller timesteps enable
higher-resolution cost evaluation near the current state,
while larger ones extend the time horizon
further ahead~\cite{bhardwaj2021storm}. For agile UAV flight, small initial timesteps ensure accurate
simulation, while subsequent timesteps are adjusted to
cover the sensor range~\cite{gmppi}.
For task-space control of manipulators, the time horizon
is divided into two segments, with a fixed timestep in the
first and a timestep adapted to the distance to the goal
in the second~\cite{kim2025single}.

Although the time horizon may vary between control updates
in these methods, it is treated as given within each MPPI
update. Consequently, the time horizon is not jointly
optimised with the control sequence through sampling.

\subsection{Contributions}
The main contributions of this work are threefold.

\begin{enumerate}[label=\roman*)]
\item \emph{Explicit time-horizon optimisation in MPPI.}
We propose TO-MPPI, a flexible extension to existing MPPI
methods that introduces \textit{only one} additional continuous
decision variable. By jointly sampling the control sequence
$U$ and a uniform timestep $\Delta t$, rollouts within the
same MPPI update can span different time horizons while
retaining a fixed number of prediction steps.
Using variational inference, we derive joint update rules
based on a common set of importance weights.

\item \emph{Execution alignment.}
To accommodate the mismatch between the optimised prediction
timestep and the fixed control period of the physical system,
we formulate an auxiliary optimisation problem.
When the prediction timestep is shorter than the control
period, a single executable input is selected to minimise
the deviation from the planned state at the end of that
period.

\item \emph{Validation across robotic tasks.}
The proposed framework is evaluated in three representative
case studies of time-critical robotic control, covering
autonomous racing, rocket landing and mobile robot navigation.
Across these tasks, incorporating timestep sampling reduces
mean completion time by 19--52\% for standard MPPI and
19--44\% for MPPI with progress costs, with modest
computational overhead.
\end{enumerate}
It is worth noting that TO-MPPI is designed to complement
existing MPPI methods. Its flexible formulation allows
explicit time-horizon optimisation to be incorporated
while retaining task-specific objectives, including
progress costs.

\section{Time-Optimal MPPI}
\label{sec:tomppi}

\begin{figure}[t]
  \centering
  \includegraphics[width=1\columnwidth]{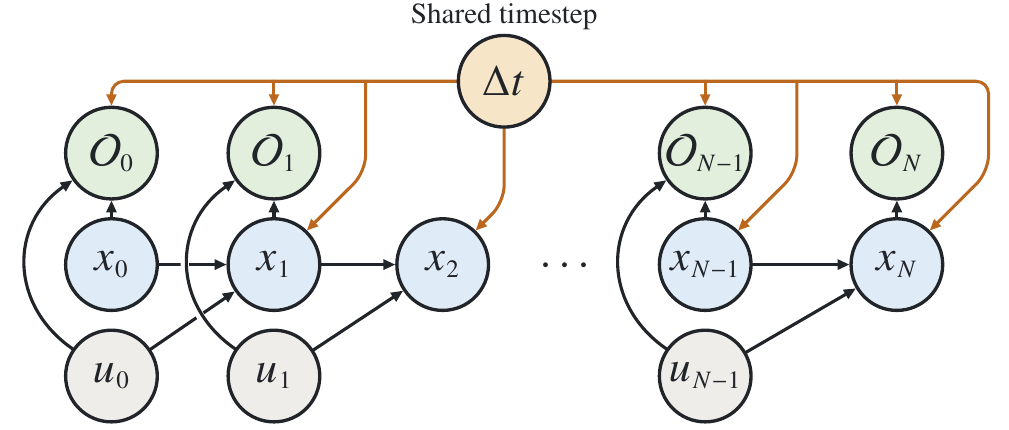}
\caption{Graphical model of TO-MPPI with fixed $N$.
Each rollout uses a single sampled timestep $\Delta t$
throughout. Orange arrows indicate the dependence of state
transitions and optimality likelihoods on $\Delta t$.
The framework extends to \emph{non-uniform timesteps}
by jointly sampling $U$ and a vector of step durations
$(\Delta t_0,\ldots,\Delta t_{N-1})$.}
  \label{fig:graphical_model}
\end{figure}

This section presents the derivation and implementation
of TO-MPPI for Problem~\ref{pb:discrete} with fixed $N$.
The information-theoretic formulation of
MPPI~\cite{williams2018information} combines a state-dependent
task cost with a quadratic control penalty.
In Problem~\ref{pb:discrete}, the running cost need not
be quadratic in $u_k$, and constraint-violation penalties
may introduce discontinuities.
To accommodate such costs, TO-MPPI extends the variational
inference formulation of MPPI~\cite{honda2026probabilistic}
to a joint distribution over $U$ and $\Delta t$.




\subsection{Optimal Distribution}
\label{sec:tomppi_dist}



To derive the joint target distribution, Problem~\ref{pb:discrete} is first represented by the graphical model in Fig.~\ref{fig:graphical_model}. Each predicted state $x_{k+1}$ depends on $x_k$, $u_k$
and the timestep $\Delta t$, which is sampled once per rollout and used for all its state transitions.
Each auxiliary optimality variable $\mathcal O_k$ takes values in $\{0,1\}$. Conditioning on $\mathcal O_{0:N}=\mathbf 1$ defines the target distribution over rollouts.
For $k<N$, $\mathcal O_k$ depends on $(x_k,u_k,\Delta t)$
through the stage cost $\ell_d$.
The terminal variable $\mathcal O_N$ depends on $x_N$
through the terminal cost $\phi_d$ and on $\Delta t$
through the total time penalty $c_TN\Delta t+c_{\Delta t}\mathds{1}_{\{\Delta t\notin\mathcal{T}\}}$.

Let $\tau=(x_{0:N},U,\Delta t)$ denote a trajectory and $J(U,\Delta t)$ denote the cost function of Problem~\ref{pb:discrete} evaluated on the rollout generated by the control sequence $U$ and timestep $\Delta t$. We use the
factorised prior
$p(U,\Delta t)=p(\Delta t)\prod_{k=0}^{N-1}p(u_k)$
and take $p(x_0)$ to be a point mass at the given initial state.
By Bayes' rule, conditioning on $\mathcal O_{0:N}=\mathbf 1$ gives
\begin{equation}
\label{eq:to_posterior}
\begin{aligned}
p(\tau\mid\mathcal O_{0:N}=\mathbf 1)
  &\propto p(\mathcal O_{0:N}=\mathbf 1\mid\tau)\,p(\tau)\\
  &= p(\mathcal O_{0:N}=\mathbf 1\mid\tau)\,
     p(x_0)\,p(U,\Delta t)\\
  &\quad\times\prod_{k=0}^{N-1}
     p(x_{k+1}\mid x_k,u_k,\Delta t).
\end{aligned}
\end{equation}

We seek a trajectory distribution $q(\tau)$ by minimising
$D_{\mathrm{KL}}(q(\tau)\,\|\,p(\tau\mid\mathcal O_{0:N}=\mathbf 1))$.
Substituting~\eqref{eq:to_posterior} and dropping a constant
independent of $q$ gives
\begin{equation}
\label{eq:to_kl}
\begin{aligned}
\min_{q(\tau)}\quad
  & \mathbb E_{q(\tau)}
      [-\log p(\mathcal O_{0:N}=\mathbf 1\mid\tau)]+D_{\mathrm{KL}}\bigl(q(\tau)\,\|\,p(\tau)\bigr).
\end{aligned}
\end{equation}
Following~\cite{honda2026probabilistic}, we use a Boltzmann
likelihood to assign higher likelihood to lower-cost rollouts:
\begin{equation}
\label{eq:to_likelihood}
p(\mathcal O_{0:N}=\mathbf 1\mid\tau)
  \propto \exp\!\left(-\frac{J(U,\Delta t)}{\lambda}\right),
\end{equation}
where $\lambda>0$ is the temperature and the proportionality
constant is independent of $\tau$.

The trajectory distributions $p(\tau)$ and $q(\tau)$ share the
same conditional state distribution $p(x_{0:N}\mid U,\Delta t)$,
as both use the given initial state and the same dynamics. By
the KL chain rule, this common conditional contributes zero:
\[
D_{\mathrm{KL}}\bigl(q(\tau)\,\|\,p(\tau)\bigr)
=
D_{\mathrm{KL}}\bigl(q(U,\Delta t)\,\|\,p(U,\Delta t)\bigr).
\]
The deterministic dynamics make the rollout cost a function of
$(U,\Delta t)$, so its expectation can also be taken under
$q(U,\Delta t)$. Substituting~\eqref{eq:to_likelihood}
into~\eqref{eq:to_kl} therefore yields
\begin{equation}
\label{eq:to_kl_problem}
\begin{aligned}
\min_{q(U,\Delta t)}\quad
  & \frac{1}{\lambda}\mathbb E_{q(U,\Delta t)}[J(U,\Delta t)] +D_{\mathrm{KL}}\bigl(q(U,\Delta t)\,\|\,p(U,\Delta t)\bigr).
\end{aligned}
\end{equation}
A smaller $\lambda$ gives more weight to the expected cost
relative to deviation from the prior. Applying the calculus of variations\footnote{Readers interested in the details of the variational derivation may consult Sec.~2.3.1
of~\cite{honda2026probabilistic}.} to~\eqref{eq:to_kl_problem} subject to the normalisation constraint yields the joint target density:
\begin{equation}
\label{eq:to_qstar}
\begin{aligned}
q^*(U,\Delta t)
  &= \frac{1}{\eta}
     \exp\!\left(-\frac{J(U,\Delta t)}{\lambda}\right)
     p(U,\Delta t),\\
\eta
  &= \mathbb E_p\!\left[
     \exp\!\left(-\frac{J(U,\Delta t)}{\lambda}\right)
     \right],
\end{aligned}
\end{equation}
where $\eta$ is the normalising constant and $\mathbb E_p$
denotes expectation under the joint prior $p(U,\Delta t)$.

\subsection{Control Input Generation}
\label{sec:tomppi_gen}

Direct sampling from the joint target distribution $q^*$ in~\eqref{eq:to_qstar} can be difficult because its shape depends on the rollout cost and the prior. To obtain a single control sequence and timestep for each update, $q^*$ is approximated by a factorised Gaussian parameterised as follows:
\begin{equation}
\label{eq:to_gauss}
\thickmuskip=2mu
\begin{aligned}
q(U,\Delta t\mid\mu_U,\mu_{\Delta t})
  &= \prod_{k=0}^{N-1}\mathcal N(u_k\mid\mu_{u_k},\Sigma_u)\times
     \mathcal N(\Delta t\mid\mu_{\Delta t},\sigma_{\Delta t}^2),
\end{aligned}
\end{equation}
where $\mu_U=(\mu_{u_0},\ldots,\mu_{u_{N-1}})$.
With $\Sigma_u$ and $\sigma_{\Delta t}^2$ fixed, the fitted
means minimise the forward KL divergence:
\begin{equation}
\label{eq:to_forward_kl}
(\mu_U^*,\mu_{\Delta t}^*)
  = \operatorname*{argmin}_{\mu_U,\mu_{\Delta t}}
    D_{\mathrm{KL}}(q^*\,\|\,q).
\end{equation}
The mean-dependent terms in this objective are expected
quadratic deviations under $q^*$. Minimising these deviations
gives the corresponding target means:
\begin{equation}
\label{eq:to_target_means}
(\mu_U^*,\mu_{\Delta t}^*)
  = \mathbb E_{q^*}[(U,\Delta t)].
\end{equation}
Let $z=(U,\Delta t)$. Substituting the target density from~\eqref{eq:to_qstar} into~\eqref{eq:to_target_means} gives
\begin{equation}
\begin{aligned}
(\mu_U^*,\mu_{\Delta t}^*)
&=\mathbb E_{q^*}[z]
 =\int z\,q^*(z)\,\mathrm{d}z\\
&=\frac{1}{\eta}\int z\,\exp\!\bigl(-J(z)/\lambda\bigr)\,p(z)\,\mathrm{d}z\\
&=\frac{\mathbb E_p\bigl[z\,\exp(-J(z)/\lambda)\bigr]}
       {\mathbb E_p\bigl[\exp(-J(z)/\lambda)\bigr]}.
\end{aligned}
\label{eq:to_prior_means}
\end{equation}

 

To estimate the expectations in~\eqref{eq:to_prior_means},
$K$ raw samples $\tilde z^{(i)}$ are drawn from the prior
$p$, chosen as the Gaussian in~\eqref{eq:to_gauss}
with the current nominal means $\mu_U$ and
$\mu_{\Delta t}$.\footnote{In practice, the clamping
strategy in~\cite{honda2026probabilistic} is extended to
the timestep. Both the sampled control inputs and timestep
are clamped to their respective admissible bounds before
rollout evaluation and the weighted update.}
Each resulting sample
is then rolled out from $x_0$ to evaluate its cost
$J^{(i)}=J(z^{(i)})$. The resulting sample-based update is
\begin{equation}
\begin{aligned}
(\mu_U^*,\mu_{\Delta t}^*)
\approx \sum_{i=1}^{K} w^{(i)}z^{(i)},\
w^{(i)}
=\frac{\exp\!\bigl(-J^{(i)}/\lambda\bigr)}
       {\sum_{j=1}^{K}\exp\!\bigl(-J^{(j)}/\lambda\bigr)}.
\end{aligned}
\label{eq:to_sample_update}
\end{equation}
The fitted Gaussian attains its highest probability density at its mean. The planned control sequence and timestep are therefore computed as follows:
\begin{equation}
    (U^*,\Delta t^*)=(\mu_U^*,\mu_{\Delta t}^*).
\end{equation}

\subsection{Execution Alignment}
\label{sec:tomppi_exec}

The timestep $\Delta t$ specifies the step duration in the prediction model only. During execution, each control input is held for the system's fixed control period $\Delta t_s$. To evaluate the planned state at the end of that period, the rollout must cover at least one control period. This requires $T=N\Delta t\ge\Delta t_s$ and gives the lower bound $\Delta t_{\min}=\Delta t_s/N$. The upper bound $\Delta t_{\max}$ limits the prediction step size to control discretisation error. Together, these bounds define the admissible timestep range $\mathcal T=[\Delta t_{\min},\Delta t_{\max}]$ in Problem~\ref{pb:discrete}.

\begin{figure}[t]
  \centering
  \includegraphics[width=1\columnwidth]{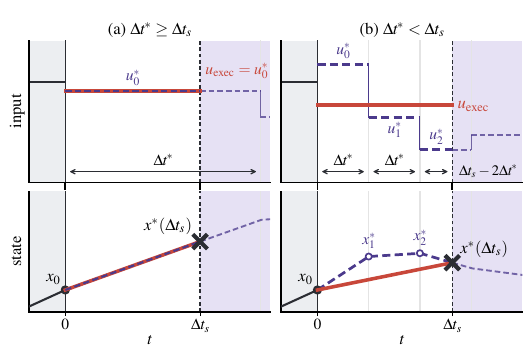}
\caption{Execution alignment over one control period
$\Delta t_s$. Dashed lines show the plan and solid red
lines show execution. Open circles mark prediction nodes
$x_k^*$ and the cross marks the planned state
$x^*(\Delta t_s)$. (a) For $\Delta t^*\geq\Delta t_s$,
$u_{\mathrm{exec}}=u_0^*$. (b) For $\Delta t^*<\Delta t_s$,
a constant input $u_{\mathrm{exec}}$ is obtained
from~\eqref{eq:to_execution_input} to minimise the
state discrepancy at $\Delta t_s$.}
  \label{fig:exec}
\end{figure}

Given the optimised plan $(U^*,\Delta t^*)$, the choice of executed input depends on whether the first planned input spans the full control period $\Delta t_s$. This gives rise to the two cases below.
\begin{enumerate}[label=\roman*)]
\item  \textit{Equal or longer timestep} ($\Delta t^*\ge\Delta t_s$)\\* 
The first planned input covers the full control period, so $u_{\mathrm{exec}}=u_0^*$, as shown in Fig.~\ref{fig:exec}(a).
\item  \textit{Shorter timestep}  ($\Delta t^*<\Delta t_s$)\\* 
The control period spans multiple prediction steps, as shown in Fig.~\ref{fig:exec}(b). Execution alignment selects a constant input for the full period using the planned state at time $\Delta t_s$ as the target. Let $j=\lfloor\Delta t_s/\Delta t^*\rfloor$ and $r=\Delta t_s-j\Delta t^*$. The first $j$ planned inputs bring the rollout to $x_j^*$ at time $j\Delta t^*$. If $r>0$, the period ends between nodes $j$ and $j+1$. The rollout then uses $u_j^*$ for the remaining duration $r$, from $j\Delta t^*$ to $\Delta t_s$. The target state is given by
\begin{equation}
x^*(\Delta t_s)=
\begin{cases}
x_j^*, & r=0,\\
f_d(x_j^*,u_j^*,r), & r>0.
\end{cases}
\end{equation}
The executed input is the admissible constant command whose predicted endpoint is closest to this target.
\begin{equation}
\label{eq:to_execution_input}
u_{\mathrm{exec}}
=\operatorname*{argmin}_{u\in\mathcal U}
\bigl\|f_d(x_0,u,\Delta t_s)-x^*(\Delta t_s)\bigr\|_W^2,
\end{equation}
where $W\succeq 0$ weights the state error. The input constraint $u\in\mathcal U$ can also be relaxed by adding a violation indicator penalty to the objective.
\end{enumerate}

Algorithm~\ref{alg:tomppi} summarises joint sampling,
plan updates and execution alignment in TO-MPPI.

\begin{algorithm}[t]
\caption{TO-MPPI}
\label{alg:tomppi}
\begin{algorithmic}[1]

\Require
\begin{tabular}[t]{@{}l@{\hspace{0.55em}}l@{}}
Model and costs
  & $\dot{x}=f(x,u)$, $\ell$, $\phi$, $c_T$ \\
Constraints
  & $\mathcal X,\mathcal U,\mathcal X_f,\mathcal T$,
    penalty weights \\
Sampling
  & $N,K,\lambda,\Sigma_u,\sigma_{\Delta t}$ \\
Execution
  & $\Delta t_s$, $W$ \\
Initial means
  & $\mu_U$, $\mu_{\Delta t}$
\end{tabular}

\State Define $f_d$ by integrating $f$ with $u$ held constant
\State Form $\ell_d$ and $\phi_d$ as in Problem~\ref{pb:discrete}
\State Measure the initial state $x_0$

\While{the task is incomplete}

  \tomppiphase{cS}{Joint sampling}
  \For{$i=1,\ldots,K$ \textbf{in parallel}}

    \State Draw $(U^{(i)},\Delta t^{(i)})
      \sim q(\cdot\mid\mu_U,\mu_{\Delta t})$

    \State $x_0^{(i)}\gets x_0$, \quad
      $J^{(i)}\gets c_T N\Delta t^{(i)}
      +c_{\Delta t}\mathds{1}_{\{\Delta t^{(i)}
      \notin\mathcal T\}}$

    \For{$k=0,\ldots,N-1$}

      \State $J^{(i)}\gets J^{(i)}
        +\ell_d(x_k^{(i)},u_k^{(i)},\Delta t^{(i)})$

      \State $x_{k+1}^{(i)}\gets
        f_d(x_k^{(i)},u_k^{(i)},\Delta t^{(i)})$

    \EndFor

    \State $J^{(i)}\gets J^{(i)}+\phi_d(x_N^{(i)})$

  \EndFor\zsaveposy{tomppi-cS-bottom}

  \tomppiphase{cU}{Joint update}

  \State Compute $w^{(i)}$ for all $i$
    using~\eqref{eq:to_sample_update}

  \State $(U^*,\Delta t^*)\gets
    \sum_{i=1}^{K}w^{(i)}(U^{(i)},\Delta t^{(i)})$
    \zsaveposy{tomppi-cU-bottom}

  \tomppiphase{cA}{Execution alignment}

  \If{$\Delta t^*\ge\Delta t_s$}

    \State $u_{\mathrm{exec}}\gets u_0^*$

  \Else

    \State Compute $x^*(\Delta t_s)$ from $(U^*,\Delta t^*)$

    \State Solve~\eqref{eq:to_execution_input}
      for $u_{\mathrm{exec}}$

  \EndIf\zsaveposy{tomppi-cA-bottom}

  \State\color{black} Hold $u_{\mathrm{exec}}$ for
    $\Delta t_s$, then measure the new state $x_0$

  \State $(\mu_U,\mu_{\Delta t})\gets(U^*,\Delta t^*)$

\EndWhile

\end{algorithmic}
\end{algorithm}

\section{Case Studies}
\label{sec:evaluation}



This section evaluates TO-MPPI in three time-critical
case studies covering autonomous racing, rocket landing
with a 13-state nonlinear model and mobile robot navigation
in Gazebo. Two fixed-timestep baselines are considered,
standard MPPI and MPPI-P. The latter incorporates a
task-specific progress cost inspired
by~\cite{zhao2025rethinking,zhai2025pa}.
To assess the effect of timestep sampling, the two baselines
are compared with their respective extensions, TO-MPPI
and TO-MPPI-P.

The evaluation considers task completion time $t_f$,
solve time per control step $t_{\mathrm{solve}}$ and
task-specific metrics. All methods are implemented in
PyTorch and run on a laptop with an Intel Core i7-11800H
CPU and an NVIDIA GeForce RTX~3070 GPU.
Unless otherwise stated, results are reported as
mean $\pm$ standard deviation over $20$ runs with
different random seeds.
All simulation parameters are provided in the accompanying
code, which will be made publicly available upon acceptance.

\subsection{Autonomous Racing}

\subsubsection{Setup}
\label{sec:car_setup}

We first demonstrate TO-MPPI on the autonomous racing task. The vehicle dynamics are described by the standard
kinematic bicycle model $\dot x=f(x,u)=[v\cos\psi,\ v\sin\psi,\ v\tan\delta/L,\ a]^\top$,
where $x=[p_x,p_y,\psi,v]^\top$ comprises the global position
$(p_x,p_y)$, heading $\psi$, and speed $v$.
The input $u=[a,\delta]^\top$ consists of the longitudinal
acceleration $a$ and steering angle $\delta$. The dynamics are integrated using the fourth-order Runge--Kutta method.


The task is to drive from start to finish as quickly as possible
while remaining within the track boundaries.
The track has a centreline length of $s_f\approx200$~m
and a width of $10$~m (Fig.~\ref{fig:car_main}(a)). Let $s$ denote the arc length along the centreline from the
start and $d$ the lateral deviation from it.
The completion time $t_f$ is the first time at which $s\ge s_f$.


The cost function consists of the following terms:
\[\begin{aligned}
\ell_{\mathrm{centre}}&=c_{\mathrm{centre}}d^2\Delta t,\quad
\ell_{\mathrm{act}}=(c_aa^2+c_\delta\delta^2)\Delta t,\\
\ell_{\mathrm{con}}&=c_{\mathrm{out}}\big(
\mathds{1}_{\{d>d^{\max}\}}+\mathds{1}_{\{v>v^{\max}\}}\big)
+c_{\mathrm{lat}}\mathds{1}_{\{|a_{\mathrm{lat}}|>a_{\mathrm{lat}}^{\max}\}},\\
\ell_{\mathrm{progress}}&=-c_p(s_{k+1}-s_k),\quad  
\phi=c_{\mathrm{terminal}}(s_f-s_N).
\end{aligned}
\label{eq:car_cost}
\]
$\ell_{\mathrm{centre}}$ and $\ell_{\mathrm{act}}$ penalise
lateral deviation from the centreline and control effort,
respectively.
The terminal cost $\phi$ encourages advancement along
the track.
$\ell_{\mathrm{progress}}$ rewards the increase
$s_{k+1}-s_k\approx\dot s\,\Delta t$ between consecutive
prediction steps.
$\ell_{\mathrm{con}}$ penalises lateral deviations exceeding
$d^{\max}=4$~m and speeds exceeding $v^{\max}=8$~m/s.
Since the kinematic model neglects tyre slip, lateral
acceleration $a_{\mathrm{lat}}=v^2\tan\delta/L$ is penalised
when $|a_{\mathrm{lat}}|>a_{\mathrm{lat}}^{\max}=6$~m/s$^2$
to avoid overestimating cornering speeds~\cite{liniger2020safe}.

Standard MPPI uses the stage cost
$\ell_d=\ell_{\mathrm{centre}}+\ell_{\mathrm{act}}
+\ell_{\mathrm{con}}$
and terminal cost $\phi_d=\phi$.
MPPI-P adds $\ell_{\mathrm{progress}}$ to the stage cost.
TO-MPPI and TO-MPPI-P additionally include the time-related
terms defined in Problem~\ref{pb:discrete}.
Once a rollout crosses the finish line, no further stage
costs or time are accumulated, and the terminal cost is
set to zero. All four controllers use $N=8$ prediction steps and
$K=1000$ rollouts.

\subsubsection{Results}
\label{sec:car_results}

\begin{figure*}[t]
  \centering
  \includegraphics[width=1\textwidth]{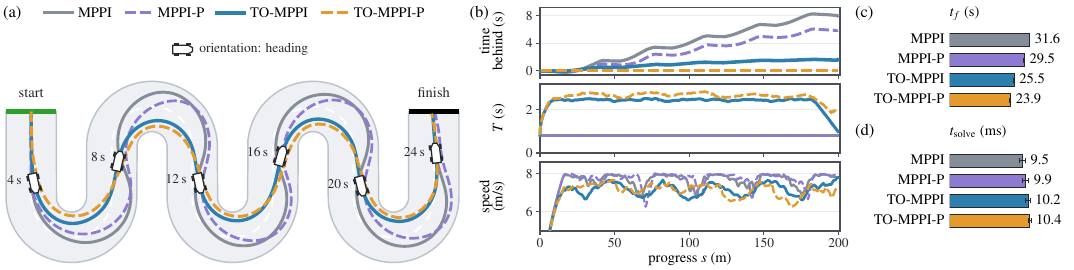}
\caption{Autonomous racing. (a) Representative trajectories.
The white dashed line marks the centreline and car icons show
TO-MPPI positions at the labelled times. (b) Time behind
TO-MPPI-P, time horizon $T$ and speed $v$ versus $s$ in the
same run. (c) Completion time $t_f$ and (d) solve time per
step $t_{\mathrm{solve}}$ (mean $\pm$ standard deviation
over 20 runs).}
  \label{fig:car_main}
\end{figure*}

\begin{table}[t]
\centering
\caption{Results of the Autonomous Racing Task}
\label{tab:car_results}
\fontsize{7.5}{9.2}\selectfont\setlength{\tabcolsep}{1.5pt}\renewcommand{\arraystretch}{1.06}
\begin{tabular*}{\columnwidth}{@{\extracolsep{\fill}}lcccc}
\toprule
Method & $t_f$ (s) & Path length (m) & Mean speed (m/s) & $t_{\mathrm{solve}}$ (ms)\\
\midrule
MPPI & $31.6\pm0.1$ & $226.8\pm1.1$ & $7.17\pm0.02$ & $\mathbf{9.5\pm0.4}$\\
MPPI-P & $29.5\pm0.2$ & $211.0\pm1.4$ & $7.16\pm0.02$ & $9.9\pm0.4$\\
TO-MPPI & $25.5\pm0.2$ & $168.9\pm1.1$ & $6.64\pm0.03$ & $10.2\pm0.3$\\
TO-MPPI-P & $\mathbf{23.9\pm0.3}$ & $156.5\pm1.1$ & $6.55\pm0.05$ & $10.4\pm0.2$\\
\bottomrule
\end{tabular*}
\end{table}


Adding timestep sampling to standard MPPI reduces mean
completion time by $19.3\%$, from $31.6$ to $25.5$~s.
For MPPI-P, the same extension reduces mean completion
time by $19.0\%$, from $29.5$ to $23.9$~s.
The corresponding increases in mean solve time per control
step are $7.4\%$ and $5.1\%$, respectively
(Table~\ref{tab:car_results} and
Fig.~\ref{fig:car_main}(c)--(d)).
All four methods maintain the vehicle within the track
boundaries throughout all runs.

In the representative run shown in
Fig.~\ref{fig:car_main}(a)--(b), TO-MPPI maintains a time
horizon of approximately $2.5$~s over most of the track,
compared with the fixed $0.8$~s horizon of standard MPPI.
The longer horizon enables TO-MPPI to anticipate turns,
brake earlier and follow a tighter racing line.
Standard MPPI brakes later and tends to follow the outer
track boundary.

Across the $20$ runs, timestep sampling reduces mean path
length by $25.5\%$ for MPPI and $25.8\%$ for MPPI-P.
In both cases, the shorter path more than compensates for
the reduction in mean speed, resulting in faster task
completion.




\subsection{Rocket Landing}
\label{sec:rocket}

\subsubsection{Setup}
\label{sec:rocket_setup}


We next evaluate TO-MPPI on rocket landing. The rocket dynamics are described by a standard nonlinear 6-DoF model with decoupled
rotational dynamics.
To account for fuel consumption, the rocket mass $m$ is
introduced as an additional state~\cite{szmuk2018successive}, yielding the following
13-dimensional model:
\[
\begin{aligned}
\ddot p_x&=\tfrac{U_4}{m}\cos\theta\cos\psi-g,\quad
\ddot p_y=\tfrac{U_4}{m}\cos\theta\sin\psi,\\
 \ddot p_z&=-\tfrac{U_4}{m}\sin\theta,\quad
\ddot\varphi=\tfrac{U_1}{I_{xx}},\quad
\ddot\theta=\tfrac{U_2}{I_{yy}},\quad
\ddot\psi=\tfrac{U_3}{I_{zz}},\\
 \dot m&=-\alpha_m U_4.
\end{aligned}
\label{eq:rocket_model}
\]
The state
$x=[\varphi,\dot\varphi,\theta,\dot\theta,\psi,\dot\psi,
p_x,\dot p_x,p_y,\dot p_y,p_z,\dot p_z,m]^\top$
comprises the attitude angles and their rates, position $p$
with altitude $p_x$ and horizontal coordinates $p_y,p_z$,
velocity $\dot p$, and mass $m$.
The input $u=[U_1,U_2,U_3,U_4]^\top$ comprises the three
control moments $U_1,U_2,U_3$ and the thrust $U_4$.
$\alpha_m>0$ is the fuel consumption coefficient.
The dynamics are integrated using the fourth-order Runge--Kutta method.

The rocket is required to land at the origin as quickly as
possible while respecting the attitude and descent limits.
The initial position and velocity are
$p(0)=[150,50,200]^\top$~m and
$\dot p(0)=[-7.5,4,10]^\top$~m/s.
Task completion requires the position error $\|p\|$ and
speed $\|\dot p\|$ to remain within $6$~m and $1.5$~m/s for $10$ consecutive seconds.
The completion time $t_f$ is defined as the start of the
first such interval.
We also report the root-mean-square position error $e_p$
over $[t_f,t_f+10\,\mathrm{s}]$ and the fuel consumption
$\Delta m=m(0)-m(t_f)$.

The cost function consists of the following terms:
\[
\begin{aligned}
\ell_{\mathrm{state}}&=x^\top Qx\,\Delta t,\quad
\ell_{\mathrm{act}}=\big[c_\tau\|U_{1:3}\|^2+c_F(U_4-mg)^2\big]\Delta t,\\
\ell_{\mathrm{con}}&=c_{\mathrm{con}}\big(\mathds{1}_{\{x\notin\mathcal X_\eta\}}
+\mathds{1}_{\{x\notin\mathcal X_\omega\}}
+\mathds{1}_{\{x\notin\mathcal X_h\}}
+\mathds{1}_{\{x\notin\mathcal X_v\}}\big),\\
\ell_{\mathrm{progress}}& =-c_p\,\hat d_k^\top(p_{k+1}-p_k),\quad
\phi=c_{\mathrm{terminal}}\,x^\top Qx.
\end{aligned}
\label{eq:rocket_cost}
\]
$\ell_{\mathrm{state}}$ and $\phi$ penalise deviations
from the target, while $\ell_{\mathrm{act}}$ penalises
control moments and thrust deviations from $mg$.
$\ell_{\mathrm{progress}}$ rewards the displacement toward the
target, where $\hat d_k=-p_k/\|p_k\|$ is the unit direction
to the target.
The set $\mathcal X_\eta$ bounds the attitude angles,
while $\mathcal X_h$ requires nonnegative altitude.
$\mathcal X_\omega$ imposes tighter angular-rate limits
near the attitude bounds, while $\mathcal X_v$ limits
descent speed to $v^{\max}$.

Standard MPPI uses the stage cost
$\ell_d=\ell_{\mathrm{state}}+\ell_{\mathrm{act}}
+\ell_{\mathrm{con}}$ and terminal cost $\phi_d=\phi$.
MPPI-P adds $\ell_{\mathrm{progress}}$ to the stage cost.
TO-MPPI and TO-MPPI-P additionally include the time-related terms.
All four controllers use $N=60$ and $K=1500$.
 

\subsubsection{Results}
\label{sec:rocket_main}

\begin{table}[t]
\centering
\caption{Results of the Rocket Landing Task}
\label{tab:rocket_results}
\fontsize{7.5}{9.2}\selectfont\setlength{\tabcolsep}{1.5pt}\renewcommand{\arraystretch}{1.06}
\begin{tabular*}{\columnwidth}{@{\extracolsep{\fill}}lcccc}
\toprule
Method & $t_f$ (s) & $e_p$ (m) & $\Delta m$ (kg) & $t_{\mathrm{solve}}$ (ms)\\
\midrule
MPPI & $113.1\pm8.1$ & $4.49\pm0.55$ & $177.5\pm11.1$ & $\mathbf{67.2\pm0.6}$\\
MPPI-P & $93.2\pm2.0$ & $3.22\pm0.30$ & $149.7\pm2.9$ & $76.2\pm0.7$\\
TO-MPPI & $54.2\pm5.1$ & $3.61\pm1.01$ & $92.5\pm7.8$ & $73.0\pm1.0$\\
TO-MPPI-P & $\mathbf{51.8\pm4.9}$ & $\mathbf{2.63\pm0.89}$ & $\mathbf{88.9\pm7.4}$ & $81.6\pm1.2$\\
\bottomrule
\end{tabular*}
\end{table}

\begin{figure*}[t]
  \centering
  \includegraphics[width=1\textwidth]{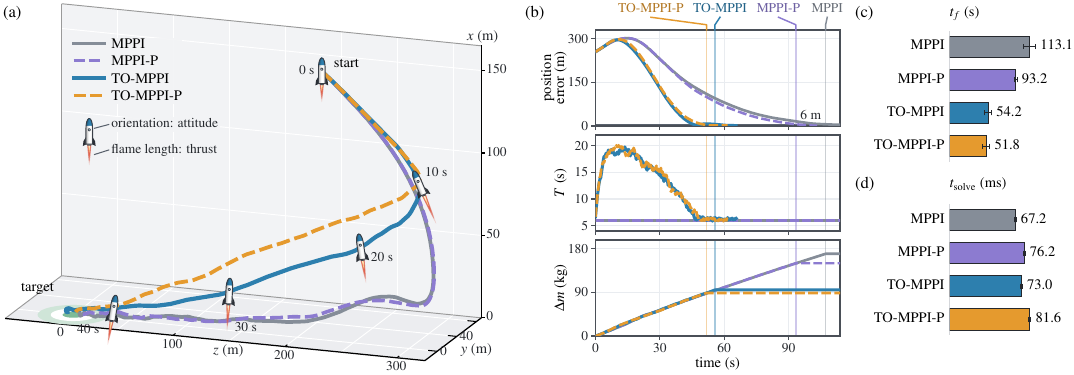}
\caption{Rocket landing. (a) Representative trajectories.
Rocket icons show TO-MPPI poses at the labelled times.
Flame length indicates thrust relative to the initial
weight $m(0)g$. (b) Position error, time horizon $T$ and
fuel consumption $\Delta m$ over time in the same run.
Vertical lines mark $t_f$. (c) Completion time $t_f$ and
(d) solve time per step $t_{\mathrm{solve}}$
(means over 20 runs).}
  \label{fig:rocket_main}
\end{figure*}




TO-MPPI reduces mean completion time by $52.1\%$ relative
to standard MPPI (from $113.1$ to $54.2$~s), and TO-MPPI-P
by $44.4\%$ relative to MPPI-P (from $93.2$ to $51.8$~s).
The corresponding increases in mean solve time per control
step are $8.6\%$ and $7.1\%$, respectively
(Table~\ref{tab:rocket_results} and
Fig.~\ref{fig:rocket_main}(c)--(d)).

In the representative run shown in
Fig.~\ref{fig:rocket_main}(a)--(b), TO-MPPI adapts its
time horizon to different phases of the landing manoeuvre.
Initially, the rocket must reverse its horizontal motion,
which requires sufficient time to redirect thrust and
reduce horizontal speed.
While the fixed $6$~s horizon of standard MPPI captures
only part of this process, TO-MPPI extends its horizon
to approximately $20$~s, enabling earlier braking at
a higher altitude.

As the rocket approaches the target, the optimised time
horizon gradually decreases.
This adaptation allows TO-MPPI to maintain a higher
approach speed while leaving sufficient time for braking.
Near the target, the benefit of additional lookahead
diminishes, and the explicit time penalty favours a
shorter horizon.

Across the $20$ runs, timestep sampling reduces mean fuel
consumption by $47.9\%$ for MPPI and $40.6\%$ for MPPI-P,
consistent with the shorter flight durations.
The corresponding reductions in root-mean-square position
error are $19.6\%$ and $18.3\%$, respectively.

\subsubsection{Execution Alignment}
\label{sec:rocket_alignment}

The optimised timestep falls below the control period
($\Delta t^*<\Delta t_s$) only within approximately
$12$~m of the target.
Across the $20$ runs, execution alignment is required
at approximately $9\%$ of the control steps within this
region on average.
Whenever triggered, the auxiliary optimisation problem
in~\eqref{eq:to_execution_input} is solved using sequential
least squares programming with $W=Q$.
The mean additional computation time per alignment
is less than $5$~ms.


\subsubsection{Performance and Computational Efficiency}
\label{sec:rocket_param}

\begin{figure}[t]
  \centering
  \includegraphics[width=1\columnwidth]{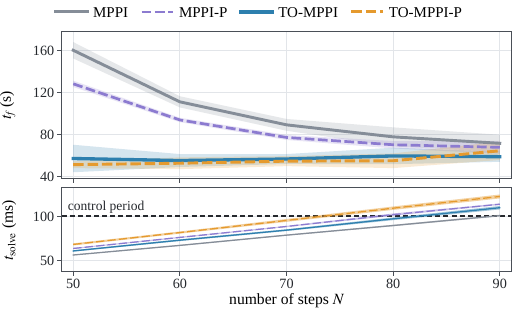}
\caption{Rocket landing. Completion time $t_f$ (top) and
solve time per step $t_{\mathrm{solve}}$ (bottom) versus $N$.
Curves show means over 20 runs and shading indicates
standard deviations. The horizontal dashed line marks
the control period.}
  \label{fig:rocket_nsweep}
\end{figure}


To investigate the trade-off between task performance and
computational cost, the number of prediction steps $N$ is
varied from $50$ to $90$ while keeping all other parameters
fixed (Fig.~\ref{fig:rocket_nsweep}).

For MPPI and MPPI-P, increasing $N$ extends the time horizon
and substantially reduces task completion time.
However, the improvement gradually diminishes as $N$
increases, while the solve time continues to grow
approximately linearly for all four methods.
At $N=90$, the mean solve times of MPPI and MPPI-P
reach or exceed the control period of $100$~ms,
limiting further increases in $N$ for real-time control.

Both TO-MPPI and TO-MPPI-P exhibit considerably less
sensitivity to $N$ in terms of task completion time.
By optimising the timestep, both methods can maintain
sufficient lookahead even with relatively few prediction
steps. The benefit of timestep sampling is therefore
particularly pronounced at smaller values of $N$.

Despite the additional computational cost of timestep
sampling at a given $N$, both TO variants with $N=50$
achieve shorter mean completion times and lower mean
solve times than their respective fixed-timestep
counterparts with $N=90$.
These results highlight the benefit of decoupling
time-horizon optimisation from the number of prediction
steps, particularly under real-time computational constraints.



\subsection{Mobile Robot Navigation}
\label{sec:gazebo}

\subsubsection{Setup}



\begin{figure}[t]
\centering
\includegraphics[width=1\columnwidth]{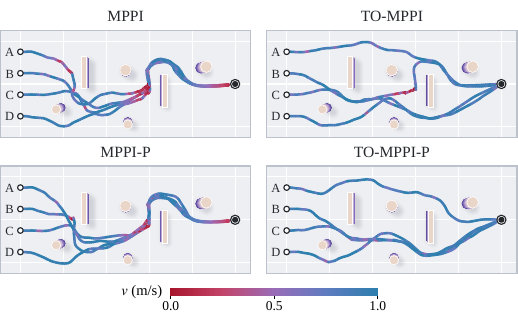}
\caption{Mobile robot navigation in Gazebo. Representative
Jackal trajectories from starting positions A--D, coloured
by linear velocity $v$.}
\label{fig:gazebo}
\end{figure}

Finally, we evaluate TO-MPPI in real-time closed-loop navigation
at $10$~Hz using a Jackal robot in Gazebo.
The robot navigates from four starting positions to a common
goal while avoiding obstacles (Fig.~\ref{fig:gazebo}). The motion of the Jackal robot is predicted using the
standard unicycle kinematic model
$\dot{x}=f(x,u)=
[v\cos\psi,\ v\sin\psi,\ \omega]^\top$,
where the state $x=[p_x,p_y,\psi]^\top$ comprises the
planar position $p=[p_x,p_y]^\top$ and heading $\psi$.
The control input $u=[v,\omega]^\top$ consists of the
linear velocity $v$ and angular velocity $\omega$.
The completion time $t_f$ is the first time at which
$\|p-p_{\mathrm g}\|\leq 0.3$~m, where $p_{\mathrm g}$
is the goal position.

The cost function consists of the following terms:
\[
\begin{aligned}
\ell_{\mathrm{act}}&=(c_vv^2+c_\omega \omega^2)\Delta t,\;
\ell_{\mathrm{con}}=c_{\mathrm{col}}\mathds{1}_{\{d(p)<d^{\min}\}},\\
\ell_{\mathrm{progress}}&=-c_p\|p_{k+1}-p_k\|,\;
\phi=c_{\mathrm{terminal}}\|p_N-p_{\mathrm g}\|^2,
\end{aligned}
\label{eq:gazebo_cost}
\]
where $d(p)$ is the distance from the robot centre to the
nearest obstacle surface.
Each controller uses $K=1000$ rollouts of $N=20$
steps per update.

\subsubsection{Results}

Timestep sampling reduces mean completion time at all four
starting positions for both MPPI and MPPI-P
(Table~\ref{tab:gazebo}).
Overall, mean completion time decreases by $38.1\%$ and
$34.2\%$, respectively, while mean solve time increases
by $12.1\%$ and $11.6\%$.

Timestep optimisation also influences route selection
in the presence of obstacles (Fig.~\ref{fig:gazebo}).
For example, from starting position A, both TO variants
consistently follow the more direct route above the two
walls, whereas MPPI and MPPI-P sometimes pass between them.
Along the latter route, the robot frequently slows to
a near stop before the second wall.
The longer time horizon allows the TO variants to
anticipate obstacles further ahead and evaluate alternative
routes earlier.

\begin{table}[t]
\centering
\caption{Results of the Mobile Robot Navigation Task}
\label{tab:gazebo}
\fontsize{7.5}{9.2}\selectfont\setlength{\tabcolsep}{1.5pt}\renewcommand{\arraystretch}{1.06}
\begin{tabular*}{\columnwidth}{@{\extracolsep{\fill}}lcccccc}
\toprule
Method & \multicolumn{5}{c}{$t_f$ (s)} & $t_{\mathrm{solve}}$ (ms)\\
\cmidrule(lr){2-6}
 & A & B & C & D & Overall & \\
\midrule
MPPI & $18.4{\pm}6.8$ & $25.0{\pm}2.9$ & $23.8{\pm}3.7$ & $23.4{\pm}1.7$ & $22.6{\pm}4.8$ & $\mathbf{22.4{\pm}0.4}$\\
MPPI-P & $17.5{\pm}5.3$ & $21.2{\pm}2.5$ & $19.5{\pm}1.8$ & $18.9{\pm}1.3$ & $19.3{\pm}3.2$ & $23.3{\pm}0.5$\\
TO-MPPI & $\mathbf{12.3{\pm}0.3}$ & $14.7{\pm}2.5$ & $14.2{\pm}3.3$ & $14.8{\pm}4.1$ & $14.0{\pm}3.0$ & $25.1{\pm}0.7$\\
TO-MPPI-P & $\mathbf{12.3{\pm}0.2}$ & $\mathbf{13.1{\pm}0.7}$ & $\mathbf{12.6{\pm}0.4}$ & $\mathbf{12.9{\pm}0.7}$ & $\mathbf{12.7{\pm}0.6}$ & $26.0{\pm}0.8$\\
\bottomrule
\end{tabular*}
\end{table}

\subsection{Discussion}

The three case studies illustrate how a longer time horizon
can lead to shorter task completion times.
In autonomous racing, a longer lookahead enables earlier braking
and tighter cornering. In rocket landing, the time horizon
extends during the initial braking manoeuvre and gradually
shortens as the rocket approaches the target.
In mobile robot navigation, anticipating obstacles further
ahead improves route selection.

TO-MPPI adapts the time horizon $T=N\Delta t$ online by
jointly optimising the prediction timestep $\Delta t$ and
control sequence $U$ with $N$ fixed.
Although the explicit time penalty favours a shorter time horizon,
a longer one can be preferred when the reduction in
task-specific costs outweighs the additional time penalty.
This trade-off allows the time horizon to adapt to the
current state and task requirements.

For both MPPI and MPPI-P, the largest relative reductions
in mean completion time are observed in rocket landing,
followed by mobile robot navigation and autonomous racing.
These results suggest that timestep optimisation may be
particularly beneficial for systems with complex dynamics
or robots operating in challenging environments, where
longer-term planning becomes increasingly important.

\section{Conclusion}
\label{sec:conclusion}


In this paper, TO-MPPI has been presented as a flexible
framework for introducing explicit time-horizon optimisation
into existing MPPI methods.
By jointly sampling the control sequence and 
timestep, the time horizon can be optimised online with
only one additional decision variable while retaining a
fixed number of prediction steps.
Shared importance weights for both updates have been
derived using variational inference.
An execution alignment strategy has also been developed
to accommodate the mismatch between the optimised
 timestep and the system's fixed control period. The effectiveness of the proposed framework has been
demonstrated in three case studies involving autonomous racing,
rocket landing and mobile robot navigation.
Across all three tasks, substantial reductions in mean
completion time have been achieved for both standard MPPI
and MPPI with progress costs, with modest computational
overhead. Future work will focus on validation on physical
robots.


\addtolength{\textheight}{-0cm}   

\bibliographystyle{IEEEtran}
\bibliography{refs} 

\end{document}